\documentclass[11pt]{article}

\usepackage[english]{babel}
\usepackage[T1]{fontenc}
\usepackage[a4paper,top=2.5cm,bottom=2.5cm,left=2.5cm,right=2.5cm]{geometry}
\usepackage{amsmath,amssymb}
\usepackage{graphicx}
\usepackage{float}
\usepackage{lineno}            % line numbers help reviewers; remove if not wanted
\usepackage[natbibapa]{apacite}
\usepackage[colorlinks=true, allcolors=blue]{hyperref}

\begin{document}

\thispagestyle{empty}
\begin{center}
{\LARGE\bfseries Improving Autoencoder Performance on Sparse Binary Data through Sparsity-Aware Loss Functions\par}

\vspace{0.8cm}
{\large
Daniyal Selani$^{a,c,*}$,
Rachel Knevel$^{a,c,d}$,
Erik B.\ van den Akker$^{a,b}$,
Marcel J.T. Reinders$^{a,b}$
\par}
\end{center}

\vspace{0.5cm}
\noindent
$^{a}$Pattern Recognition and Bioinformatics, Faculty of Electrical Engineering, Mathematics and Computer Science, Delft University of Technology, Van Mourik Broekmanweg 6, 2628 XE Delft, Delft, The Netherlands\\[0.15cm]
$^{b}$Department of Biomedical Data Sciences, Leiden University Medical Center, Albinusdreef 2, 2333 ZA, Leiden, The Netherlands\\[0.15cm]
$^{c}$Department of Rheumatology, Leiden University Medical Center,Albinusdreef 2, 2333 ZA, Leiden, The Netherlands\\[0.15cm]
$^{d}$Translational \& Clinical Research Institute, Faculty of Medical Sciences, Newcastle University, Newcastle upon Tyne, UK. 
% TODO: check affiliation assignment b/c per author before submitting.

\vspace{0.5cm}
\noindent\textbf{Author email addresses (institutional):}\\[0.1cm]
% TODO: replace every placeholder with the institutional address entered in EM.
Daniyal Selani: \texttt{d.selani@tudelft.nl}\\
Rachel Knevel: \texttt{r.knevel@lumc.nl}\\
Erik B.\ van den Akker: \texttt{e.b.van\_den\_akker@lumc.nl}\\
Marcel Reinders: \texttt{m.j.t.reinders@tudelft.nl}

\vspace{0.5cm}
\noindent$^{*}$\textbf{Corresponding author:} Daniyal Selani, \texttt{d.selani@tudelft.nl}

\newpage
\setcounter{page}{1}
% \linenumbers

% ===============================================================
% MANUSCRIPT
% ===============================================================
\begin{center}
{\LARGE\bfseries Improving Autoencoder Performance on Sparse Binary Data through Sparsity-Aware Loss Functions\par}
\end{center}

\begin{abstract}
Autoencoders are commonly trained with reconstruction losses such as mean squared error (MSE) or binary cross-entropy (BCE). In real-world applications featuring sparse binary data, such as recommender systems, clinical symptom checkers, and metadata processing, these objectives can be dominated by the many zero entries. This allows models to obtain low reconstruction loss while insufficiently recovering the rare non-zero entries that often carry the most informative signal. In this work, we investigate reconstruction loss design as a simple but underexplored mechanism for improving sparse binary autoencoder learning in applied settings. We adapt imbalance-aware objectives, including weighted MSE, weighted BCE, focal loss, and Dice loss, to the autoencoder reconstruction setting and compare them with standard MSE and BCE. Across multiple real-world sparse binary datasets spanning healthcare, entertainment, and e-commerce domains, we evaluate per-entry reconstruction quality, preservation of feature dependencies, embedding structure, and downstream predictive performance. Our results show that while MSE and BCE can perform strongly on conventional element-wise reconstruction metrics, sparsity-aware losses more consistently preserve complex relational structures and produce latent embeddings that yield substantially higher accuracy in downstream predictive tasks. These findings indicate that for machine learning practitioners, the reconstruction loss acts as a critical inductive bias in sparse binary autoencoders and should be treated as a central, application-specific design choice rather than a default implementation detail.
\end{abstract}

\noindent\textbf{Keywords:} Autoencoders; Sparse binary data; Reconstruction loss; Class imbalance; Representation learning; Focal loss

\section{Introduction}

Autoencoders are widely used for representation learning, dimensionality reduction, and data reconstruction. By learning to reproduce their input through a lower-dimensional latent representation, they can capture structure in high-dimensional data. Their effectiveness depends not only on the architecture, but also on the reconstruction objective, which determines which errors are emphasized during training and what information is preserved in the learned representation.

Sparse binary data present a particular challenge for standard reconstruction objectives. In such data, most entries are zero, while the relatively rare non-zero entries often carry the most meaningful signal. This setting arises in applications such as recommender systems, questionnaire data, symptom profiles, and one-hot encoded metadata. When trained with conventional losses such as MSE or BCE, an autoencoder can achieve a low reconstruction loss by accurately predicting the many zero entries, while still failing to recover rare positives. As a result, good performance under the training objective may not correspond to useful reconstruction or effective representation learning.

While previous work has acknowledged the difficulty of training autoencoders on sparse data, most approaches have targeted architectural or procedural modifications, such as denoising \citep{vincent2008extracting}, masked autoencoders \citep{he2022masked}, and variational formulations \citep{kingma2013auto}. In contrast, the design of reconstruction losses has received little attention.

We address this gap by adapting imbalance-aware objectives that have proven effective in domains such as object detection and medical image segmentation. Specifically, we extend focal loss \citep{lin2017focal}, Dice loss \citep{milletari2016vnet,sudre2017generalised}, and weighted variants of MSE/BCE to the autoencoder setting, and systematically evaluate their impact on both reconstruction fidelity and representation quality. Crucially, to demonstrate the broad utility of these objectives across diverse applications, we benchmark our approach on real-world datasets spanning recommender systems (Netflix), entertainment metadata (IMDB), and healthcare symptom checkers (Rheumatic diseases).

\section{Related Work}

Autoencoders typically minimize MSE or BCE; the latter can be interpreted as a Bernoulli negative log-likelihood \citep{kingma2013auto}. To handle sparsity, prior work has emphasized architectural or procedural variants, including denoising autoencoders \citep{vincent2008extracting} and masked autoencoders \citep{he2022masked}.

In contrast, other machine learning domains have emphasized loss design as a key mechanism for handling imbalance. The focal loss \citep{lin2017focal}, introduced for dense object detection, downweights abundant ``easy negatives'' and increases the contribution of rare positives, improving learning under extreme imbalance. Dice loss \citep{milletari2016vnet,sudre2017generalised} directly optimizes overlap between prediction and ground truth. These examples demonstrate how tailoring loss functions to reflect data imbalance can substantially improve performance.

Reconstruction losses also shape the geometry of the learned latent space. It is well-established that objectives defined in a feature space, rather than pixel space, produce representations that better align with semantic and perceptual similarity. \citet{johnson2016perceptual} showed that replacing pixel-wise objectives with ``perceptual'' losses derived from a pretrained network yields superior results in image transformation tasks. More recent self-supervised methods have taken this concept further by discarding pixel reconstruction entirely; contrastive frameworks \citep{chen2020simple} learn powerful representations by optimizing an objective solely within the embedding space. This dual role of the objective, governing both reconstruction and representation, suggests that imbalance-aware losses may benefit autoencoders beyond per-entry fidelity.

\section{Loss and Sparsity}
Sparse binary data create a strong imbalance between the number of zero and non-zero entries. In autoencoder reconstruction, this imbalance affects the optimization objective directly: losses that aggregate errors over all entries may be dominated by the majority zero class. In this section, we formalize this issue and introduce sparsity-aware alternatives to standard reconstruction losses.

\subsection{Measuring sparsity}
Let $X\in\{0,1\}^{n\times d}$ denote a binary dataset with $n$ samples and $d$ features. For a feature $j \in [d]$, the probability of observing a 1 is $p_j$ and the probability of observing a 0 is $s_j$, as defined by:
\begin{equation}
\begin{aligned}
    p_j &= \frac{1}{n}\sum_{i=1}^{n}X_{ij}, \\
    s_j &= 1-p_j
\end{aligned}
\end{equation}
The overall dataset sparsity is the average across features:
\begin{equation}
    s\left(X\right)=\frac{1}{d}\sum_{j=1}^{d}s_j
\end{equation}
When $s(X)$ is close to one, most entries in the data matrix are zero, and the positive entries are rare.

\subsection{Standard reconstruction losses under sparsity}

Consider an autoencoder that maps an input $x \in \{0,1\}^d$ to a reconstruction $\hat{x} \in [0,1]^d$. Standard reconstruction objectives minimize an average over all input dimensions. For mean squared error this is defined by:
\begin{equation}
\mathrm{MSE}(x,\hat{x}) = \frac{1}{d} \sum_{j=1}^d \Big( p_j \left(1 - \hat{x}_j\right)^2 + s_j \hat{x}_j^2 \Big)
\end{equation}
For binary cross-entropy it is defined by:
\begin{equation}
\mathrm{BCE}(x,\hat{x}) = - \frac{1}{d} \sum_{j=1}^d \Big( p_j \log \hat{x}_j + s_j\log \big(1 - \hat{x}_j\big) \Big)
\end{equation}

\begin{figure}[htbp]
    \centering
    \includegraphics[width=0.8\textwidth]{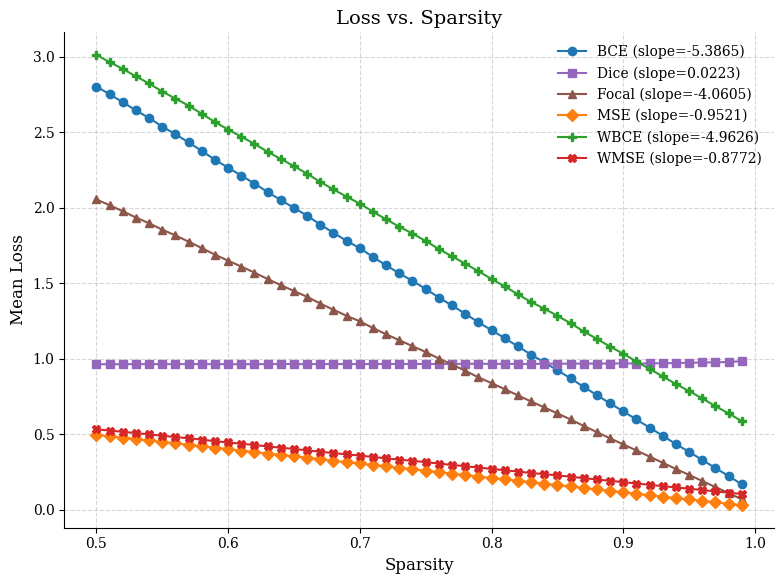}
    \caption{Expected loss values of a randomly generated tensor $\hat{x}$ against a highly sparse target $x$ ($s(x)\approx0.999$) for different reconstruction losses as reconstruction sparsity increases ($s(\hat{x})\in [0.5,0.999]$). MSE/BCE have a slightly steeper negative slope, as compared to their modified variants. Dice loss remains largely invariant to sparsity.}
    \label{fig:loss_v_sp}
\end{figure}

As sparsity increases ($s_j \to 1$, $p_j \to 0$), the $\hat{x}_j^2$ term dominates for MSE and the $\log (1-\hat{x}_j)$ term dominates for BCE. Thus, both losses become insensitive to rare positives, by rewarding trivial all-zero predictions. As a result, low reconstruction loss may not imply that the model has captured the rare events or feature dependencies that are most relevant for downstream analysis. Figure~\ref{fig:loss_v_sp} illustrates how the different reconstruction losses respond as the reconstruction becomes sparser.

\subsection{Sparsity-aware losses}
A natural first step to counter imbalance is to upweight the positive terms directly, yielding weighted variants:
\begin{itemize}
\item Weighted MSE (WMSE):
\begin{equation}
    \mathrm{WMSE}\left(x,\hat{x}\right)=\frac{1}{d}\sum_{j=1}^{d}\left[w_j x_j(1-\hat{x}_j)^2+\left(1-x_j\right)\hat{x}_j^2\right]
\end{equation}
\item Weighted BCE (WBCE):
\begin{equation}
    \mathrm{WBCE}\left(x,\hat{x}\right)=-\frac{1}{d}\sum_{j=1}^{d}\left[w_j x_j \log \hat{x}_j +\left(1-x_j\right)\log\left(1-\hat{x}_j\right)\right]
\end{equation}
\end{itemize}
In our experiments, $w_j$ is chosen as a function of feature prevalence so that rarer features receive larger positive weights. We define $w_j=\beta+\log \frac{1}{p_j}$, $\beta > 1$, where $\beta$ controls the baseline positive weight.

Focal loss \citep{lin2017focal} further addresses imbalance, adapting BCE to dynamically scale the loss of easy-to-predict examples:
\begin{equation}
    \mathrm{FocalLoss}\left(x,\hat{x}\right)=-\frac{1}{d}\sum_{j=1}^{d}\left[\alpha\left(1-\hat{x}_j\right)^\gamma x_j\log{\hat{x}_j}+\left(1-\alpha\right)\hat{x}_j^{\gamma}\left(1-x_j\right)\log{\left(1-\hat{x}_j\right)}\right]
\end{equation}
where $\gamma >0$ is the focusing parameter. The focusing parameter reduces the weight of confident predictions, so that rare positives and harder cases dominate the gradient. For example, if $x=0$ is reconstructed correctly with high confidence ($\hat{x} = 0.01$), its contribution under BCE is $-\log(0.99) \approx 0.01$, but with focal loss and $\gamma = 2$ the term is additionally scaled by $(0.01)^2 = 10^{-4}$, making it $10{,}000\times$ smaller. This shift suppresses the overwhelming influence of easy zeros, allowing rare positives to guide learning.

Finally, Dice loss \citep{milletari2016vnet,sudre2017generalised} originates in segmentation tasks with extreme class imbalance:
\begin{equation}
    \mathrm{DiceLoss}\left(x,\hat{x}\right)=1-\frac{2\sum_{j=1}^{d}{x_j\hat{x}_j}+\epsilon}{\sum_{j=1}^{d}x_j+\sum_{j=1}^{d}\hat{x}_j+\epsilon}
\end{equation}
Dice directly optimizes overlap between predictions and true positives, ignoring true negatives entirely. While this ensures rare positives remain influential, gradients may vanish at extreme sparsity levels.

Together, these losses represent different ways of changing the reconstruction objective under sparsity. Weighted losses explicitly increase the cost of missing positives, focal loss suppresses easy majority-class reconstructions, and Dice loss focuses directly on positive overlap. The following experiments evaluate how these choices affect reconstruction fidelity, feature-dependency preservation, embedding structure, and downstream performance.

\section{Experimental Setup and Results}
To assess our claims experimentally, we train autoencoders for each dataset on each loss. For all experiments, we keep the architecture and hyperparameters of the autoencoder fixed, as detailed in Appendix~\ref{app:experiments}, varying only the reconstruction loss.

\subsection{Datasets}

We evaluate the reconstruction losses on five sparse binary benchmark settings derived from three data sources. The datasets differ in sparsity, dimensionality, and application context, allowing us to assess whether sparsity-aware losses behave consistently across both moderate and extreme sparsity regimes. Full dataset statistics, including feature dimensions and train, validation, and test sizes, are reported in Appendix~\ref{app:datasets}.

The Netflix datasets are binarized user-item interaction matrices derived from the Netflix Prize data \citep{bennett2007netflix}. Each row represents a user, each column represents an item, and an entry of one indicates that a user interacted with the corresponding item. We use three variants with different sparsity levels to evaluate performance under increasingly sparse recommender-system settings.
The IMDB dataset consists of binarized metadata features describing movies or shows, obtained from Kaggle \citep{imdb_kaggle}, including one-hot encoded attributes such as language, country, and content type. In addition to reconstruction and embedding evaluation, this dataset is used for a downstream regression task in which embeddings are used to predict IMDB ratings.

The Rheumatic dataset contains binary questionnaire responses from \textit{Rheumatic?}, an online symptom checker for people suspecting a rheumatic disease \citep{knevel2022rheumatic,lundberg2023population}. Each row corresponds to a respondent and each feature represents a yes/no symptom or questionnaire item. This dataset represents a more moderately sparse setting and is used for downstream classification of self-reported diagnostic outcomes.

Together, these datasets cover sparsity levels ranging from approximately $s = 0.85$ to $s = 0.999$, enabling evaluation across both moderately sparse and extremely sparse binary settings.

\subsection{Evaluation metrics}
\label{sec:metrics}

We evaluate each reconstruction loss along three complementary dimensions: reconstruction quality, embedding structure, and downstream utility. This is important because, in sparse binary data, conventional reconstruction metrics may not fully capture whether rare positives, feature dependencies, or useful latent structure are preserved.

First, we assess reconstruction quality using average precision and a pairwise contingency score \citep{sdmetrics}. Average precision treats each reconstructed entry as a probabilistic prediction of the corresponding binary input value and evaluates how well the model ranks true positives above negatives. It therefore provides a conventional measure of per-entry reconstruction performance. To assess whether reconstructions preserve dependencies between features, we also use a pairwise contingency score. Reconstructions are binarized using a threshold of $t = 0.5$, and normalized pairwise contingency tables are compared between the original and reconstructed data. The score is restricted to rows with at least one non-zero entry so that evaluation focuses on non-trivial sparse patterns rather than all-zero cases.

Second, we evaluate the structure of the learned embeddings. Trustworthiness measures the extent to which local neighborhoods in the original input space are preserved in the latent space \citep{venna2001neighborhood}. Higher trustworthiness indicates that samples close in the original sparse representation remain close after encoding. We also compute Calinski--Harabasz (CH) scores in the embedding space using two types of labels: clusters obtained by DBSCAN \citep{ester1996density} and groups defined by per-sample sparsity. The CH score measures the clustering quality by balancing intra-cluster compactness and inter-cluster separation \citep{calinski1974dendrite}. The DBSCAN-based score assesses whether the embedding contains compact and well-separated unsupervised clusters, while the sparsity-group score evaluates whether the embedding preserves structure associated with differences in input sparsity.

Third, we evaluate downstream utility by training simple predictive models on the learned embeddings. For the IMDB dataset, we train a linear regression model to predict real-valued ratings and report $R^2$. For the Rheumatic dataset, we train logistic regression models to predict self-reported diagnostic outcomes and report average precision across labels. These downstream evaluations test whether the learned embeddings retain information that is useful beyond reconstruction itself.

\subsection{Results}
We compare the reconstruction losses across three complementary aspects of autoencoder performance: reconstruction quality, embedding structure, and downstream utility. The results show that the choice of loss function changes the type of information preserved by the autoencoder. Standard MSE and BCE are often competitive on per-entry reconstruction metrics, but sparsity-aware losses more consistently preserve feature dependencies and produce embeddings that are useful for downstream tasks. This indicates that the reconstruction objective affects not only reconstruction accuracy, but also the structure of the learned latent space.

\subsubsection{Reconstruction quality}
\begin{figure}[H]
    \centering
    \includegraphics[width=0.8\textwidth]{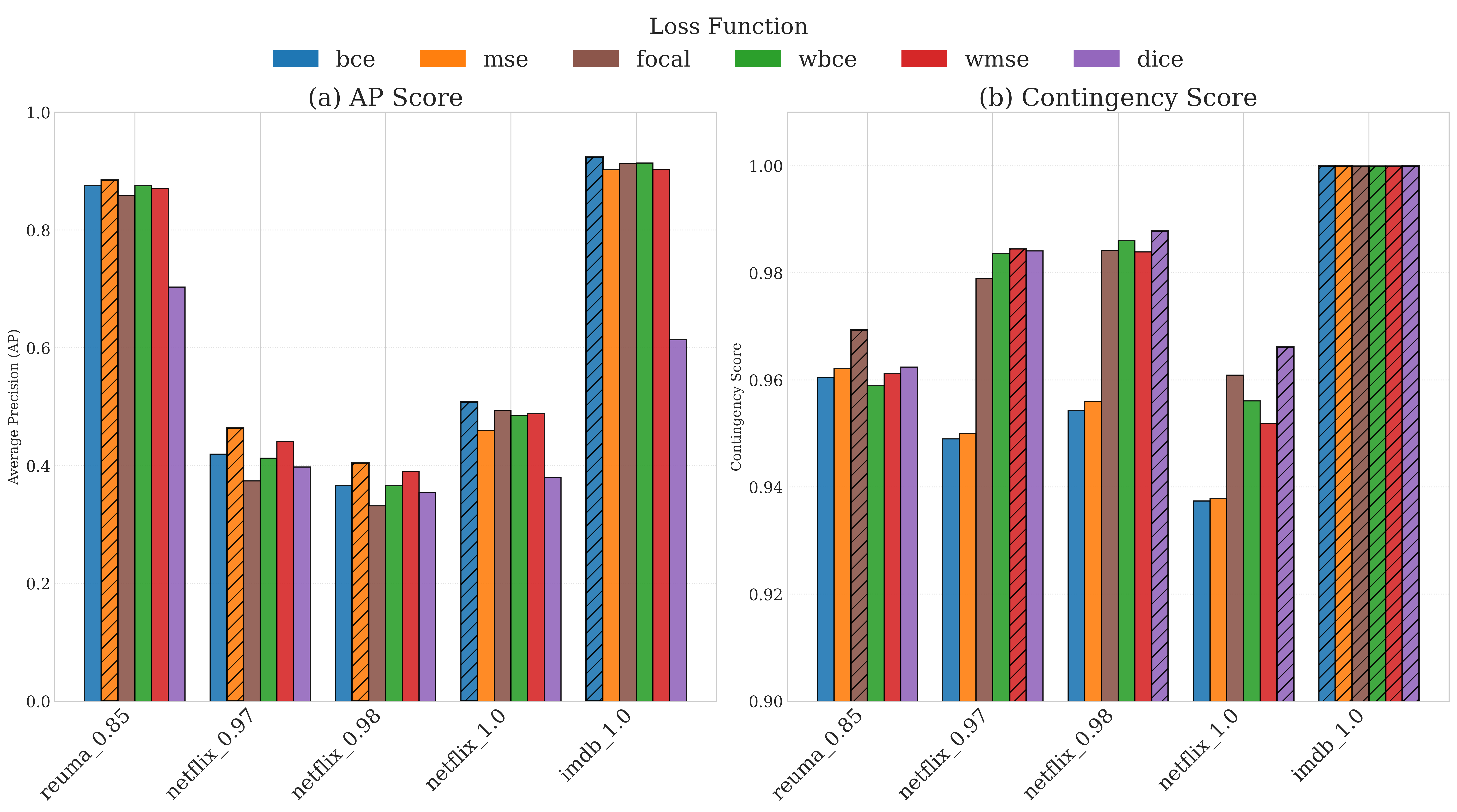}
    \caption{Reconstruction quality across datasets and sparsity levels. The best performing losses are marked with stripes for each dataset and metric. (a) Average Precision scores and (b) Pairwise Contingency scores for AE reconstruction using different loss functions.}
    \label{fig:recon}
\end{figure}

Figure~\ref{fig:recon} compares reconstruction quality using average precision and the pairwise contingency score. Average precision evaluates whether reconstructed values rank true positive entries above negatives. Under this metric, MSE and BCE perform strongly across several datasets. This is expected because both losses optimize per-entry reconstruction and encourage confident predictions close to the observed binary targets. In sparse binary data, where most entries are zero, such objectives can yield reconstructions that are sharply concentrated near zero while still assigning relatively higher scores to some positive entries.

However, average precision captures only one aspect of reconstruction quality. It evaluates the ranking of individual entries, but does not directly assess whether the reconstructed data preserve relationships between features. The pairwise contingency score provides a complementary view by comparing feature co-occurrence structure between the original and reconstructed data after binarization. Under this metric, sparsity-aware losses perform more favorably: weighted losses, focal loss, and Dice loss consistently outperform BCE and MSE across datasets on the contingency score, indicating they recover aspects of the sparse structure that are not fully reflected in per-entry ranking performance.

\begin{figure}[htbp]
    \centering
    \includegraphics[width=1\textwidth]{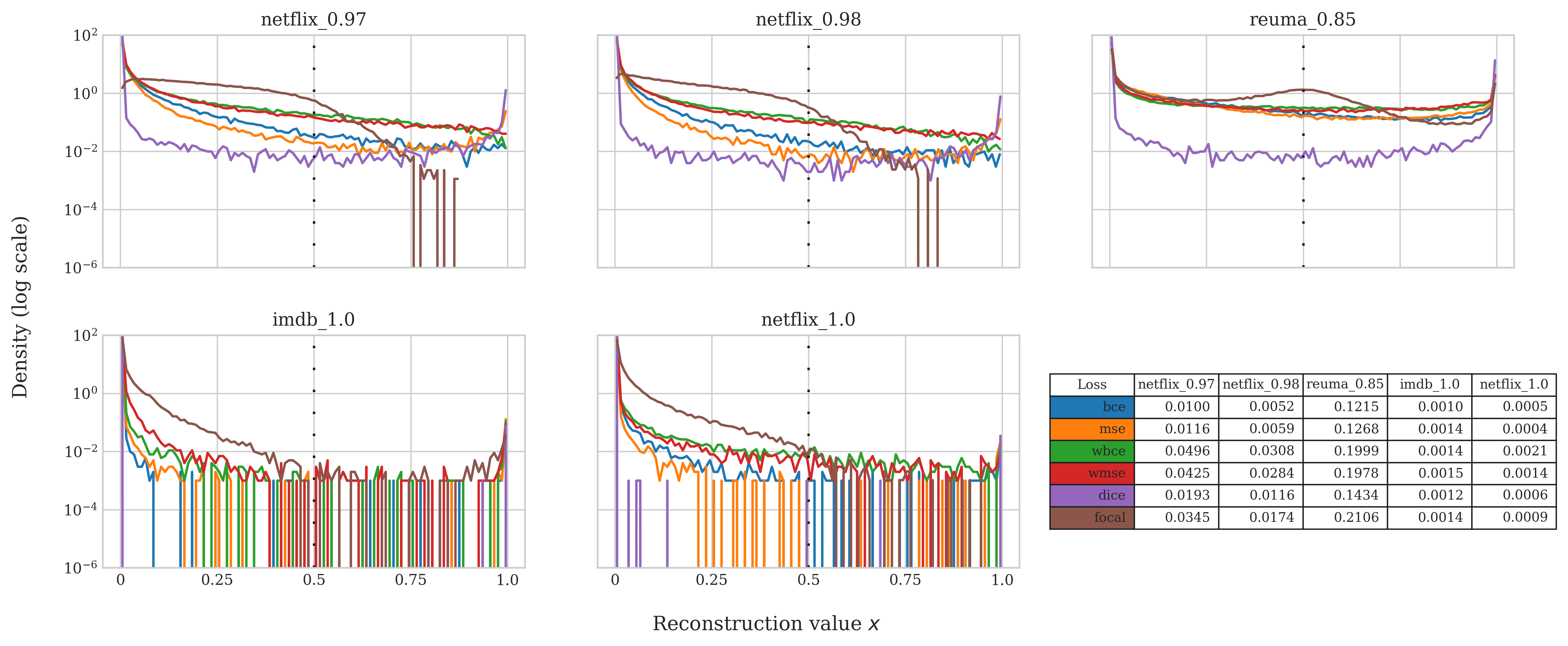}
    \caption{Distribution of reconstruction values across different loss functions on multiple datasets. Each curve shows the histogram density (log-scaled) of per-entry reconstructions, with the dashed line marking the threshold $t=0.5$. The legend reports the mass right to the threshold. As sparsity increases, the distribution across experiments becomes less smooth. In high sparsity datasets ($s\approx 1$), Dice only predicts values close to 0 or 1.}
    \label{fig:recon_dist}
\end{figure}

Figure~\ref{fig:recon_dist} helps explain these differences by showing the distribution of reconstructed values across losses. MSE and BCE produce reconstructions that are more concentrated near zero, reflecting the dominance of zero entries in the training objective. Sparsity-aware losses assign more probability mass to intermediate and positive-valued reconstructions. Because these intermediate values reduce the sharp, decisive separation in individual entry rankings, they tend to lower the overall average precision score. However, by preventing the model from collapsing too strongly toward an all-zero pattern, this shift in probability mass better preserves higher-order relational information, leading to the observed improvements in the contingency score.


\subsubsection{Embedding structure}

\begin{figure}[htbp]
    \centering
    \includegraphics[width=1\textwidth]{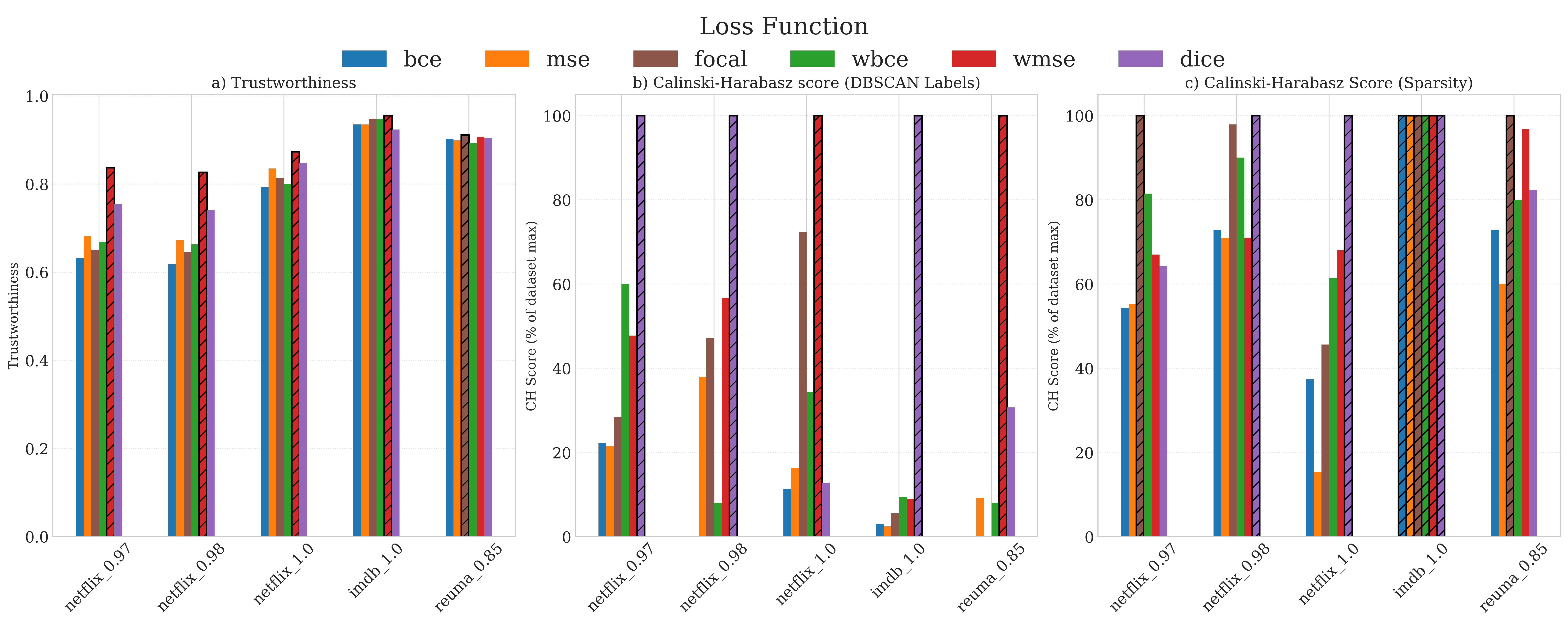}
    \caption{Embedding space evaluation across losses. The best performing losses are marked with stripes for each dataset and metric. (a) Trustworthiness: scale from 0 (worst) to 1 (best). (b) CH score on labels from unsupervised clustering (DBSCAN) of the embedding space, scaled from 0 to 100. Each value is represented as a percentage of the maximum score achieved for its respective dataset. (c) CH score on sparsity labels, where the labels are generated by calculating how sparse a sample is. Scaled similarly to (b).}
    \label{fig:emb}
\end{figure}

Figure~\ref{fig:emb} evaluates whether the different reconstruction losses lead to different latent-space geometries. This is important because autoencoders are often used not only to reconstruct data, but also to obtain embeddings for visualization, clustering, or downstream prediction.

The trustworthiness results show that sparsity-aware losses generally improve local neighborhood preservation, with WMSE demonstrating a clear advantage over standard BCE and MSE across datasets. Higher trustworthiness indicates that samples that are close in the original input space remain close in the learned embedding. This suggests that emphasizing rare positives and reducing the dominance of easy zeros helps the autoencoder retain finer-grained relationships among samples. Focal loss is particularly effective in this respect, which is consistent with its design: by downweighting easy reconstructions, it shifts learning toward entries that are more informative for distinguishing samples.

The Calinski--Harabasz (CH) scores provide a complementary view of global embedding structure. When cluster labels are obtained using DBSCAN, higher scores indicate that the learned embeddings form compact and well-separated clusters. Sparsity-aware losses, especially Dice and WMSE, tend to improve these scores relative to standard losses, yielding substantially higher CH scores overall. This suggests that the embeddings learned under these objectives are not only locally faithful, but also better organized at the cluster level.

Sparsity-aware losses have better results on the embedding space metrics when compared to MSE or BCE (Figure~\ref{fig:emb}). Focal loss is particularly effective, balancing local neighborhood preservation (trustworthiness) with global cluster separation (CH score). WBCE and WMSE also perform strongly and reliably across both metrics, while Dice emphasizes global grouping but can be less stable for local structure. The IMDB dataset naturally clusters by metadata categories (e.g., language--country pairs), which align closely with sparsity patterns. This makes sparsity-defined clusters more separable in the embedding space, boosting CH scores across all losses.

A similar pattern is observed when CH scores are computed using sparsity-defined groups. These scores measure whether the latent space reflects differences in per-sample sparsity. In sparse binary datasets, per-sample sparsity can be an important organizing factor because it reflects the amount of observed signal in each sample. Losses that explicitly account for imbalance appear better able to represent this structure.

\subsubsection{Downstream utility}
\begin{figure}[H]
    \centering
    \includegraphics[width=1\textwidth]{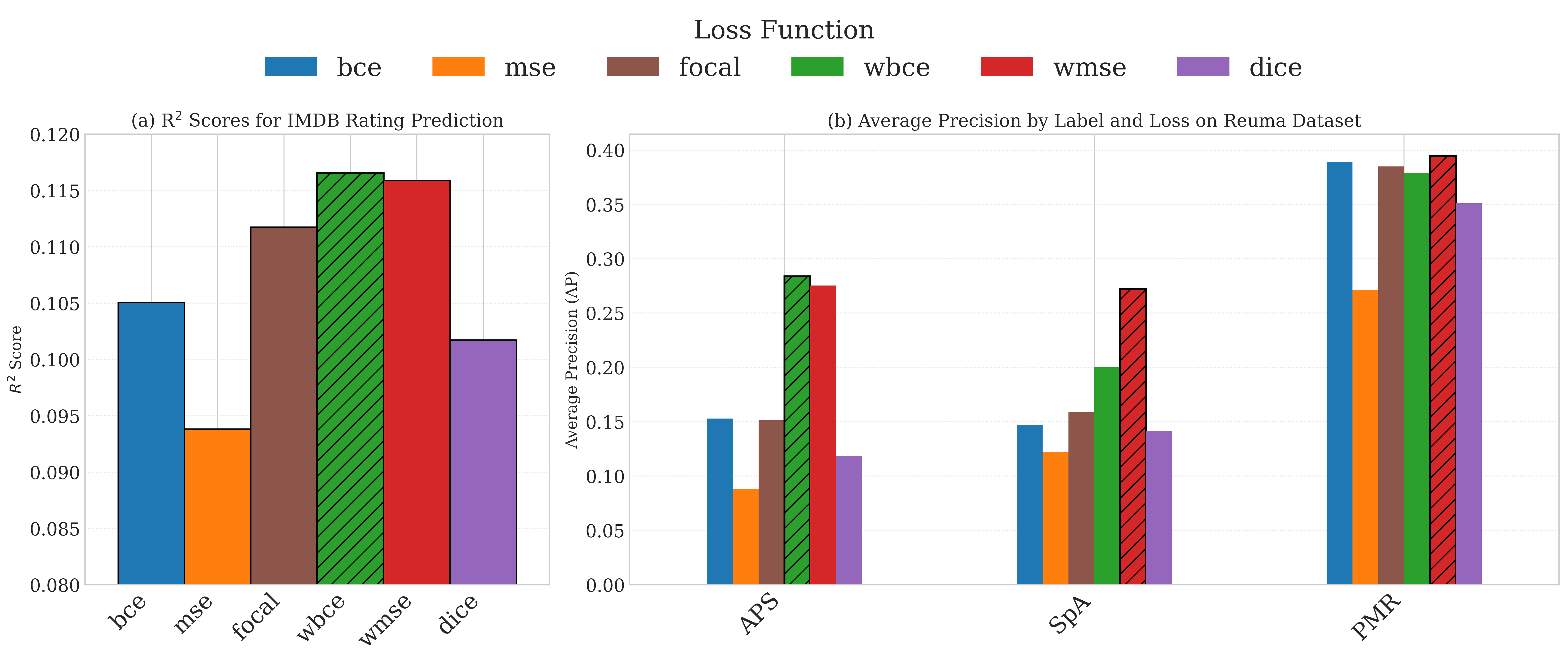}
    \caption{Downstream performance on (a) IMDB, fitting a linear regression model on embeddings to predict ratings, and (b) the Rheumatic dataset, fitting a logistic classifier on embeddings to predict self-reported diagnosis of APS (antiphospholipid syndrome), SpA (spondyloarthritis) and PMR (polymyalgia rheumatica). The best performing losses are marked for each dataset.}
    \label{fig:downstream}
\end{figure}

Figure~\ref{fig:downstream} evaluates whether the differences in embedding structure translate into improved downstream performance. For IMDB, embeddings are used to predict real-valued ratings with linear regression. For the Rheumatic dataset, embeddings are used to predict self-reported diagnostic outcomes with logistic regression.

The downstream results show that sparsity-aware losses, particularly weighted BCE and weighted MSE, produce embeddings with better predictive utility than those obtained with standard MSE or BCE. For example, in the IMDB regression task, weighted BCE noticeably improves the $R^2$ score compared to standard BCE, and similarly boosts average precision across diagnostic labels in the Rheumatic dataset. This suggests that the improvements observed in embedding structure are not only geometric artifacts, but correspond to information that is useful for external prediction tasks. Weighted losses are especially effective in this setting because they provide a stable and direct correction for the imbalance between zero and non-zero entries. By increasing the cost of missing positives while still retaining an element-wise reconstruction objective, they balance sensitivity to rare events with stable optimization.

Focal loss and Dice loss also provide useful alternatives, but their behavior is more task-dependent. Focal loss can improve representation quality by reducing the influence of easy zeros, which is beneficial when rare positives help distinguish samples. Dice loss focuses most strongly on positive overlap and can therefore improve the recovery of rare positive structure, but it may be less stable when samples contain extremely few positives.

\begin{figure}[H]
    \centering
    \includegraphics[width=1\textwidth]{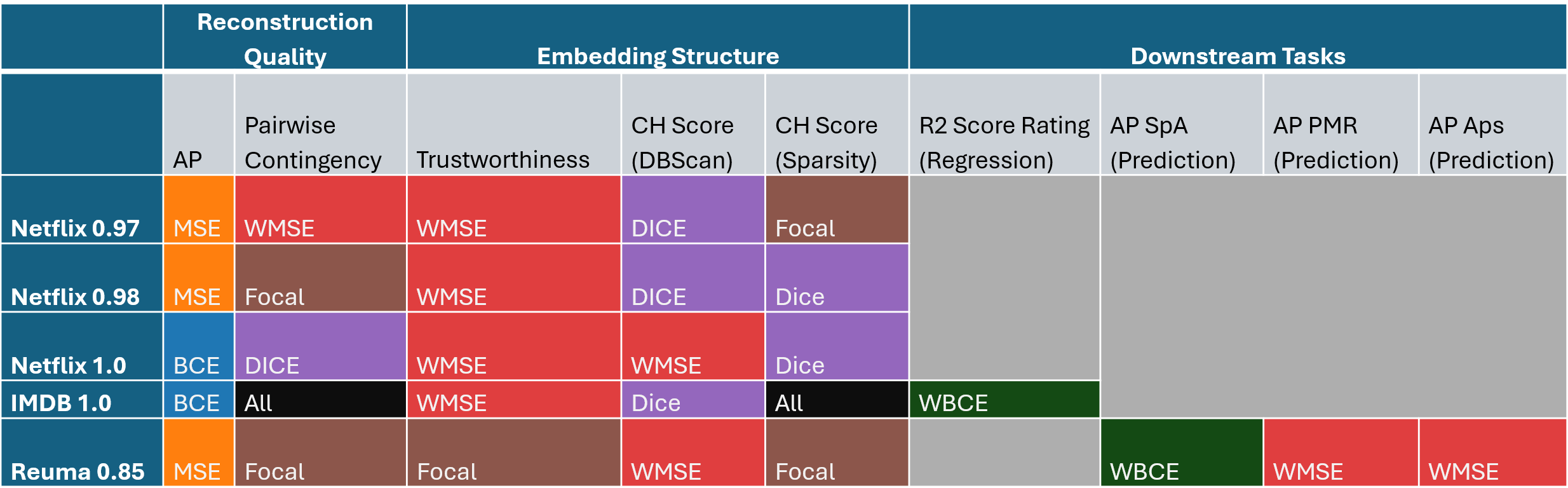}
    \caption{Summary of which reconstruction loss achieves the best performance for each dataset--metric combination. Each cell marks the top-performing loss, allowing direct comparison across reconstruction, embedding, and downstream tasks.}
    \label{fig:overview}
\end{figure}

\section{Conclusion}
This study examined reconstruction loss design as a simple but important factor in training autoencoders on sparse binary data. While autoencoder research often focuses on architectural choices or training procedures, our results show that the reconstruction objective itself can substantially influence what the model learns. Even when the architecture, optimizer, and training setup are kept fixed, changing the loss function affects reconstruction behavior, feature-dependency preservation, latent-space structure, and downstream predictive utility across diverse application domains.

Figure~\ref{fig:overview} summarizes the best-performing reconstruction loss for each dataset--metric combination. The results show that no single loss dominates across all settings, highlighting that loss selection is an application-specific design choice. Standard MSE and BCE remain competitive, and in some cases perform best, for conventional per-entry reconstruction. This makes them suitable for applications where the reconstructed entries themselves are the final output. However, in highly sparse data, good per-entry performance can partly reflect the dominance of the majority zero class, resulting in models that accurately reconstruct zeros but fail to preserve rare positive entries and the dependencies among them.

Sparsity-aware losses shift this trade-off. Weighted MSE and weighted BCE increase the influence of rare positives, focal loss reduces the contribution of easy reconstructions, and Dice loss emphasizes overlap with the positive class. These changes make the losses less dominated by abundant zeros and more sensitive to non-trivial sparse patterns. As a result, sparsity-aware objectives more consistently preserve relational structure and yield embeddings that are highly useful for downstream applications, such as predicting clinical diagnostic outcomes or user ratings. This suggests that loss functions act as vital inductive biases: they shape not only the reconstruction output, but also the geometry and applied utility of the learned latent representation.

Among the sparsity-aware objectives, the weighted losses showed particularly robust downstream performance. This suggests that simple prevalence-based reweighting can be an effective and stable correction for sparse binary reconstruction in applied settings. Focal loss was especially useful for improving aspects of embedding structure, while Dice loss provided a more extreme alternative that was less stable under extreme sparsity. These observations suggest that different sparsity-aware losses may be useful for different objectives, rather than serving as interchangeable replacements for MSE or BCE.

This work has several limitations. First, the experiments focus on sparse binary datasets. Many applied domains contain sparse count-valued, ordinal, or mixed-type data, where reconstruction losses must account for different data-generating assumptions. Second, we used a fixed autoencoder architecture to isolate the effect of the loss function. This makes the comparison controlled, but it does not address possible interactions between loss functions and architectural choices such as deeper encoders, variational formulations, attention mechanisms, or explicit sparsity constraints. Third, the weighting schemes and loss hyperparameters were not exhaustively optimized. Larger gains may be possible with dataset-specific tuning, adaptive weighting, or hybrid objectives that combine per-entry reconstruction with relational or embedding-based terms.

Future work should therefore extend sparsity-aware reconstruction objectives beyond binary data and study how they interact with more expressive autoencoder architectures. Another promising direction is to develop adaptive loss functions that adjust positive weighting or focusing strength during training based on feature prevalence, reconstruction difficulty, or downstream validation criteria. Finally, evaluation should continue to go beyond conventional reconstruction metrics, especially in applications where the learned embedding is the primary output of interest.

% ---------------------------------------------------------------
% Declarations (Elsevier standard headings, placed before references)
% ---------------------------------------------------------------
\section*{CRediT authorship contribution statement}
% TODO: fill in with the CRediT roles agreed by all authors, e.g.:
\textbf{Daniyal Selani:} Conceptualization, Methodology, Software, Formal analysis, Investigation, Visualization, Writing.
\textbf{Rachel Knevel:} Writing, Editing, Supervision.
\textbf{Erik B.\ van den Akker:} Writing, Editing, Supervision, Methodology.
\textbf{Marcel Reinders:} Writing, Editing, Supervision, Methodology.

\section*{Declaration of competing interest}
The authors declare that they have no known competing financial interests or personal relationships that could have appeared to influence the work reported in this paper.

\section*{Data availability}
% TODO: adapt to the actual situation for each dataset.
The Netflix Prize data are publicly available \citep{bennett2007netflix}. The IMDb data are publicly available on Kaggle \citep{imdb_kaggle}. The \textit{Rheumatic?} symptom-checker data \citep{knevel2022rheumatic} are not publicly available due to [privacy/consent restrictions]; [describe access conditions]. Code for the experiments is available at [repository URL].

\section*{Reproducibility}
All datasets used in this work are described in Appendix~\ref{app:datasets}. The details of the autoencoders and experiments are listed in Appendix~\ref{app:experiments}. The details of the evaluation experiments are listed in Appendix~\ref{app:evaluation}.

\section*{Funding}
This project has received funding from the Horizon Europe programme under grant agreement number 10108071 (Stratification of Patients using advanced Integrative modeling of Data for the Rheumatic Diseases [SPIDERR]).
% TODO: verify the grant number (Horizon Europe numbers normally have 9 digits).

\section*{Declaration of generative AI and AI-assisted technologies in the manuscript preparation process}
During the preparation of this work the authors used Google Gemini and ChatGPT in order to assist with grammar correction, citation checking and LaTeX formatting. After using these tools/services, the authors reviewed and edited the content as needed and take full responsibility for the content of the published article.

% ---------------------------------------------------------------
% Appendices
% ---------------------------------------------------------------
\appendix

\section{Datasets}
\label{app:datasets}

\begin{table}[H]
\caption{Benchmark dataset descriptions.}
\label{table:benchmark_datasets}
\centering
\begin{tabular}{lrrrrrl}
\hline
\textbf{Dataset} & \textbf{Sparsity} & \textbf{\# Features} & \textbf{Train size} & \textbf{Test size} & \textbf{Val. size} & \textbf{Downstream task} \\
\hline
Netflix\_1.0  & 0.9987  & 4498 & 144827 & 48277 & 48278 & N/A \\
Netflix\_0.97 & 0.97    & 470  & 34600  & 4325  & 4324  & N/A \\
Netflix\_0.98 & 0.98    & 675  & 25840  & 3230  & 3231  & N/A \\
IMDB\_1.0     & 0.99965 & 2265 & 7164   & 895   & 896   & Regression (ratings) \\
Reuma\_0.85   & 0.85    & 488  & 16136  & 2017  & 2017  & Classification (self-reported diagnosis) \\
\hline
\end{tabular}
\end{table}

\begin{table}[H]
\caption{Descriptions of the benchmark datasets. See Table~\ref{table:benchmark_datasets} for additional information.}
\label{table:benchmark_descriptions}
\centering
\begin{tabular}{lp{0.65\textwidth}}
\hline
\textbf{Dataset} & \textbf{Description} \\
\hline
Netflix\_1.0  & Binarized version of the Netflix Prize dataset \citep{bennett2007netflix}. Rows are users, columns are content; a 1 indicates that a user has watched the content. \\
Netflix\_0.97 & Filtered version of Netflix\_1.0. Features and samples are iteratively removed at random to reduce sparsity. \\
Netflix\_0.98 & Similar to Netflix\_0.97. \\
IMDB\_1.0     & Binarized dataset of content descriptions obtained from Kaggle \citep{imdb_kaggle}. Features are one-hot encoded for language, country and content type. \\
Reuma\_0.85   & Questionnaire responses from the \textit{Rheumatic?} symptom checker \citep{knevel2022rheumatic}. Rows are users, columns are yes or no questions. \\
\hline
\end{tabular}
\end{table}

\section{Experiment details}
\label{app:experiments}

Parameters for focal loss: $\alpha = 0.75$, $\gamma = 2$.

Hyperparameters for autoencoders (shared across all experiments):
\begin{itemize}
    \item \textbf{Input/Output layers}: Match the dimensionality of the dataset.
    \item \textbf{Activation functions}: ReLU for all layers except the final output layer, which uses a sigmoid activation.
    \item \textbf{Architecture}:
    \begin{itemize}
        \item Encoder hidden layer: 200 units
        \item Latent dimension: 50
        \item Decoder hidden layer: 200 units
    \end{itemize}
    \item \textbf{Normalization}: Batch normalization applied between layers.
    \item \textbf{Optimizer}: Adam with a learning rate of $1 \times 10^{-6}$.
    \item \textbf{Initialization}: Xavier uniform initialization.
\end{itemize}
All models were trained on the train split of the datasets, with early stopping based on the validation split. All evaluations were done on the test split of the respective datasets.

\section{Evaluation details}
\label{app:evaluation}

This appendix provides additional details on how the evaluation metrics described in Section~\ref{sec:metrics} were applied in our experiments.

\subsection{Reconstruction quality}
\begin{itemize}
    \item \textbf{Average Precision (AP):} Reconstructions were treated as probabilistic predictions of binary inputs. Each input dimension was evaluated as a binary classification problem, with AP computed by ranking reconstructed values against the ground truth.
    \item \textbf{Pairwise Contingency Score:} Reconstructions were binarized with threshold $t=0.5$. For each dataset, we computed normalized contingency tables between original and reconstructed features, restricted to rows with at least one non-zero entry. The final score is 1 minus the $\ell_1$ distance between normalized contingency tables.
\end{itemize}

\subsection{Embedding structure}
\begin{itemize}
    \item \textbf{Trustworthiness:} Computed by comparing $k$-nearest neighbors ($k=15$) in the original input space versus the learned embedding space. Higher scores indicate greater preservation of local neighborhoods.
    \item \textbf{Calinski--Harabasz (CH) Score:}
    \begin{itemize}
        \item \textit{DBSCAN clusters:} CH scores were computed on cluster labels obtained by DBSCAN \citep{ester1996density} applied to the embedding space.
        \item \textit{Sparsity groups:} CH scores were computed on clusters defined by per-sample sparsity. For each dataset, the sparsity of each sample was calculated as the fraction of zero entries, and samples were then binned into 10 equally spaced groups.
    \end{itemize}
\end{itemize}

\subsection{Downstream utility}
\begin{itemize}
    \item \textbf{Regression (IMDB):} A linear regression model was trained on embeddings to predict real-valued IMDB ratings. Performance was measured by $R^2$.
    \item \textbf{Classification (Rheumatic):} Logistic regression was trained on embeddings to predict diagnostic outcomes (APS, SpA, PMR). Performance was measured by Average Precision (AP) across labels.
\end{itemize}

% ---------------------------------------------------------------
% References: APA style, alphabetical, unnumbered (Action Required #2)
% ---------------------------------------------------------------
\bibliographystyle{apacite}
\bibliography{sample}

@inproceedings{vincent2008extracting,
  author    = {Vincent, Pascal and Larochelle, Hugo and Bengio, Yoshua and Manzagol, Pierre-Antoine},
  title     = {Extracting and composing robust features with denoising autoencoders},
  booktitle = {Proceedings of the 25th International Conference on Machine Learning},
  pages     = {1096--1103},
  year      = {2008},
  publisher = {ACM},
  doi       = {10.1145/1390156.1390294}
}

@inproceedings{he2022masked,
  author    = {He, Kaiming and Chen, Xinlei and Xie, Saining and Li, Yanghao and Doll{\'a}r, Piotr and Girshick, Ross},
  title     = {Masked autoencoders are scalable vision learners},
  booktitle = {Proceedings of the IEEE/CVF Conference on Computer Vision and Pattern Recognition},
  pages     = {16000--16009},
  year      = {2022},
  doi       = {10.1109/CVPR52688.2022.01553}
}

@inproceedings{lin2017focal,
  author    = {Lin, Tsung-Yi and Goyal, Priya and Girshick, Ross and He, Kaiming and Doll{\'a}r, Piotr},
  title     = {Focal loss for dense object detection},
  booktitle = {Proceedings of the IEEE International Conference on Computer Vision},
  pages     = {2980--2988},
  year      = {2017},
  doi       = {10.1109/ICCV.2017.324}
}

@inproceedings{sudre2017generalised,
  author    = {Sudre, Carole H. and Li, Wenqi and Vercauteren, Tom and Ourselin, Sebastien and Cardoso, M. Jorge},
  title     = {Generalised {D}ice overlap as a deep learning loss function for highly unbalanced segmentations},
  booktitle = {Deep Learning in Medical Image Analysis and Multimodal Learning for Clinical Decision Support},
  series    = {Lecture Notes in Computer Science},
  volume    = {10553},
  pages     = {240--248},
  year      = {2017},
  publisher = {Springer},
  doi       = {10.1007/978-3-319-67558-9_28}
}

@inproceedings{milletari2016vnet,
  author    = {Milletari, Fausto and Navab, Nassir and Ahmadi, Seyed-Ahmad},
  title     = {{V-Net}: Fully convolutional neural networks for volumetric medical image segmentation},
  booktitle = {2016 Fourth International Conference on 3D Vision (3DV)},
  pages     = {565--571},
  year      = {2016},
  publisher = {IEEE},
  doi       = {10.1109/3DV.2016.79}
}

@inproceedings{kingma2013auto,
  author    = {Kingma, Diederik P. and Welling, Max},
  title     = {Auto-encoding variational {B}ayes},
  booktitle = {2nd International Conference on Learning Representations},
  year      = {2014},
  url       = {https://arxiv.org/abs/1312.6114}
}

@inproceedings{johnson2016perceptual,
  author    = {Johnson, Justin and Alahi, Alexandre and Fei-Fei, Li},
  title     = {Perceptual losses for real-time style transfer and super-resolution},
  booktitle = {Computer Vision -- ECCV 2016},
  series    = {Lecture Notes in Computer Science},
  volume    = {9906},
  pages     = {694--711},
  year      = {2016},
  publisher = {Springer},
  doi       = {10.1007/978-3-319-46475-6_43}
}

@inproceedings{chen2020simple,
  author    = {Chen, Ting and Kornblith, Simon and Norouzi, Mohammad and Hinton, Geoffrey},
  title     = {A simple framework for contrastive learning of visual representations},
  booktitle = {Proceedings of the 37th International Conference on Machine Learning},
  series    = {Proceedings of Machine Learning Research},
  volume    = {119},
  pages     = {1597--1607},
  year      = {2020}
}

@inproceedings{venna2001neighborhood,
  author    = {Venna, Jarkko and Kaski, Samuel},
  title     = {Neighborhood preservation in nonlinear projection methods: An experimental study},
  booktitle = {Artificial Neural Networks -- ICANN 2001},
  series    = {Lecture Notes in Computer Science},
  volume    = {2130},
  pages     = {485--491},
  year      = {2001},
  publisher = {Springer}
}

@article{calinski1974dendrite,
  author  = {Cali{\'n}ski, Tadeusz and Harabasz, Jerzy},
  title   = {A dendrite method for cluster analysis},
  journal = {Communications in Statistics},
  volume  = {3},
  number  = {1},
  pages   = {1--27},
  year    = {1974},
  doi     = {10.1080/03610927408827101}
}

@inproceedings{ester1996density,
  author    = {Ester, Martin and Kriegel, Hans-Peter and Sander, J{\"o}rg and Xu, Xiaowei},
  title     = {A density-based algorithm for discovering clusters in large spatial databases with noise},
  booktitle = {Proceedings of the Second International Conference on Knowledge Discovery and Data Mining},
  pages     = {226--231},
  year      = {1996},
  publisher = {AAAI Press}
}

@inproceedings{bennett2007netflix,
  author    = {Bennett, James and Lanning, Stan},
  title     = {The {N}etflix {P}rize},
  booktitle = {Proceedings of KDD Cup and Workshop 2007},
  year      = {2007}
}

@misc{sdmetrics,
  author = {{DataCebo}},
  title  = {{SDMetrics} ({V}ersion {X.Y.Z})},
  type   = {Computer software},
  year   = {2023},
  url    = {https://docs.sdv.dev/sdmetrics}
}

@article{knevel2022rheumatic,
  author  = {Knevel, R. and Knitza, J. and Hensvold, A. and Circiumaru, A. and Bruce, T. and Evans, S. and Maarseveen, T. and Maurits, M. and {Beaart-van de Voorde}, L. and Simon, D. and Kleyer, A. and Johannesson, M. and Schett, G. and Huizinga, T. and Svanteson, S. and Lindfors, A. and Klareskog, L. and Catrina, A.},
  title   = {{Rheumatic?}---{A} digital diagnostic decision support tool for individuals suspecting rheumatic diseases: {A} multicenter pilot validation study},
  journal = {Frontiers in Medicine},
  volume  = {9},
  pages   = {774945},
  year    = {2022},
  doi     = {10.3389/fmed.2022.774945}
}

@article{lundberg2023population,
  author  = {Lundberg, K. and Qin, L. and Aulin, C. and van Spil, W. E. and Maurits, M. P. and Knevel, R.},
  title   = {Population-based user-perceived experience of {Rheumatic?}: {A} novel digital symptom-checker in rheumatology},
  journal = {RMD Open},
  volume  = {9},
  number  = {2},
  pages   = {e002974},
  year    = {2023},
  doi     = {10.1136/rmdopen-2022-002974}
}

@misc{imdb_kaggle,
  author       = {{ahmedosamamath}},
  title        = {{IMDb} complete dataset collection (2025)},
  type         = {Data set},
  howpublished = {Kaggle},
  year         = {2025},
  url          = {https://www.kaggle.com/datasets/ahmedosamamath/imdb-dataset}
}

\end{document}